\documentclass[]{article} 
\usepackage[preprint]{colm2026conference}

\usepackage{microtype}
\usepackage{hyperref}
\usepackage{url}
\usepackage{booktabs}
\usepackage{float}
\usepackage{multirow}

\usepackage{lineno}

\definecolor{ourpurple}{HTML}{7760FB}
\definecolor{ourgreen}{HTML}{5CAD70}

\definecolor{darkblue}{rgb}{0, 0, 0.5}
\hypersetup{colorlinks=true, citecolor=ourgreen, linkcolor=ourgreen, urlcolor=ourgreen}

\usepackage{amsmath}
\usepackage[noabbrev]{cleveref}
\usepackage{caption}
\usepackage{subcaption}
\usepackage{graphicx}
\usepackage{inconsolata}
\usepackage{underscore}
\usepackage{siunitx}

\usepackage{titlesec}
\titlespacing*{\paragraph}{\parindent}{0.25ex}{1ex}

\crefformat{section}{\S#2#1#3}
\crefformat{subsection}{\S#2#1#3}
\crefformat{subsubsection}{\S#2#1#3}
\crefformat{paragraph}{\P#2#1#3}
\crefformat{subparagraph}{\P#2#1#3}
\crefmultiformat{section}{\S#2#1#3}{ and~\S#2#1#3}{, \S#2#1#3}{, and~\S#2#1#3}
\crefmultiformat{subsection}{\S#2#1#3}{ and~\S#2#1#3}{, \S#2#1#3}{, and~\S#2#1#3}
\crefmultiformat{subsubsection}{\S#2#1#3}{ and~\S#2#1#3}{, \S#2#1#3}{, and~\S#2#1#3}
\crefmultiformat{paragraph}{\P\P#2#1#3}{ and~#2#1#3}{, #2#1#3}{, and~#2#1#3}
\crefmultiformat{subparagraph}{\P\P#2#1#3}{ and~#2#1#3}{, #2#1#3}{, and~#2#1#3}
\crefrangeformat{section}{\mbox{\S\S#3#1#4--#5#2#6}}
\crefrangeformat{subsection}{\mbox{\S\S#3#1#4--#5#2#6}}
\crefrangeformat{subsubsection}{\mbox{\S\S#3#1#4--#5#2#6}}
\crefrangeformat{paragraph}{\mbox{\P\P#3#1#4--#5#2#6}}
\crefrangeformat{subparagraph}{\mbox{\P\P#3#1#4--#5#2#6}}
\crefname{part}{Part}{Parts}
\Crefname{part}{Part}{Parts}
\crefname{chapter}{Ch.}{Ch.}
\Crefname{chapter}{Ch.}{Ch.}
\crefname{footnote}{Fn.}{Fn.}
\Crefname{footnote}{Fn.}{Fn.}
\crefname{figure}{Figure}{Figures}
\crefname{table}{Table}{Tables}
\crefname{subfigure}{Figure}{Figures}
\Crefname{subfigure}{Figure}{Figures}
\crefname{subtable}{Table}{Tables}
\Crefname{subtable}{Table}{Tables}
\crefname{appsec}{Appendix}{Appendices}
\Crefname{appsec}{Appendix}{Appendices}
\crefname{algocf}{Algorithm}{Algorithms}
\Crefname{algocf}{Algorithm}{Algorithms}

\usepackage{enumitem}
\setlist[enumerate,itemize]{topsep=0pt,itemsep=0pt,leftmargin=18pt}

\newcommand{\stat}[1]{#1}
\newcommand{\dataset}[1]{{\color{ourpurple}#1}}

\newcommand{\modname}{BullsEye}

\title{\modname: Webcam Eye-Tracking in the Browser with a Hybrid Geometric–Neural Design
}

\author{Maxime Rivest$^{1}$, Christopher Potts$^{1,2}$, Moritz Sudhof$^{1}$ \\
${}^{1}$Bigspin AI, ${}^{2}$Stanford University\\
\texttt{\{maxime, cgpotts, moritz\}@bigspin.ai}}

\begin{document}

\ifcolmsubmission
\linenumbers
\fi

\maketitle

\begin{abstract}
Webcam-based eye-trackers are widely used across diverse scientific and industrial contexts, and recent approaches (WebEyeTrack, SaccadeJS) perform accurate gaze estimation while running entirely in the browser. 
In this paper, we establish a new state of the art for lightweight in-browser eye-tracking with \modname, a compact, easy-to-use tool that supports privacy-preserving federated learning. \modname\ uses a hybrid geometric--neural design: explicit 3D geometry components estimate head pose from face landmarks, rotate a virtual camera to level the eyes, and intersect the predicted gaze ray with the screen. The primary learned component is a \stat{5.19M-parameter} eye-strip model, initialized from SaccadeJS and fine-tuned on about \stat{20 minutes of video (6,472 frames)} from one person. 
On the \mbox{MPIIFaceGaze} and \mbox{ETH-XGaze} benchmarks, 
\modname\ outperforms both SaccadeJS and WebEyeTrack at every calibration budget, and most decisively with few targets. It trails UniGaze-B16, but that model has \stat{86M} parameters and thus deploys successfully in-browser in only \stat{31\%} of sessions in our evaluations vs.~\stat{100\%} success for \modname.
In addition, \modname\ outperforms SaccadeJS in head-to-head calibration experiments, especially in conditions involving head tilt. 
Federated learning is also effective: for each new user, we train a lightweight LoRA locally in \mbox{WebAssembly} right inside the browser tab, and no video leaves their computer. Aggregating these anonymous \mbox{LoRAs} across participant groups reduces median error on our stress tests from \stat{6.10 to 5.27\,cm}. 
We release \modname\ as an open-source, open-weights tool to enable others to collect high-quality eye-tracking data in a privacy-preserving way: \url{https://github.com/bigspinai/bullseye}
\end{abstract}

\section{Introduction}

Webcam-based eye-trackers are widely used in diverse scientific and industrial contexts to understand where people look, to control user interfaces via eye movements, and to create remote screening and diagnostic tools in healthcare, among other areas. While these devices do not have the precision of dedicated infrared hardware, they are comparatively lightweight and inexpensive, enabling applications that would otherwise be infeasible.

Recent years have seen remarkable progress on webcam-based eye-trackers that run in a web browser, preserve user privacy, and perform accurate gaze estimation. Many of these approaches adopt \emph{hybrid geometric--neural designs} \citep{ververas20243dgazenet,sun2024activegaze, davalos2025webeyetrack,saccadejs}: they combine explicit 3D geometry with learned neural networks to reduce storage and memory requirements as much as possible while still tracking user gaze with high precision.

\begin{figure}[tp]
\centering
\includegraphics[width=1\textwidth]{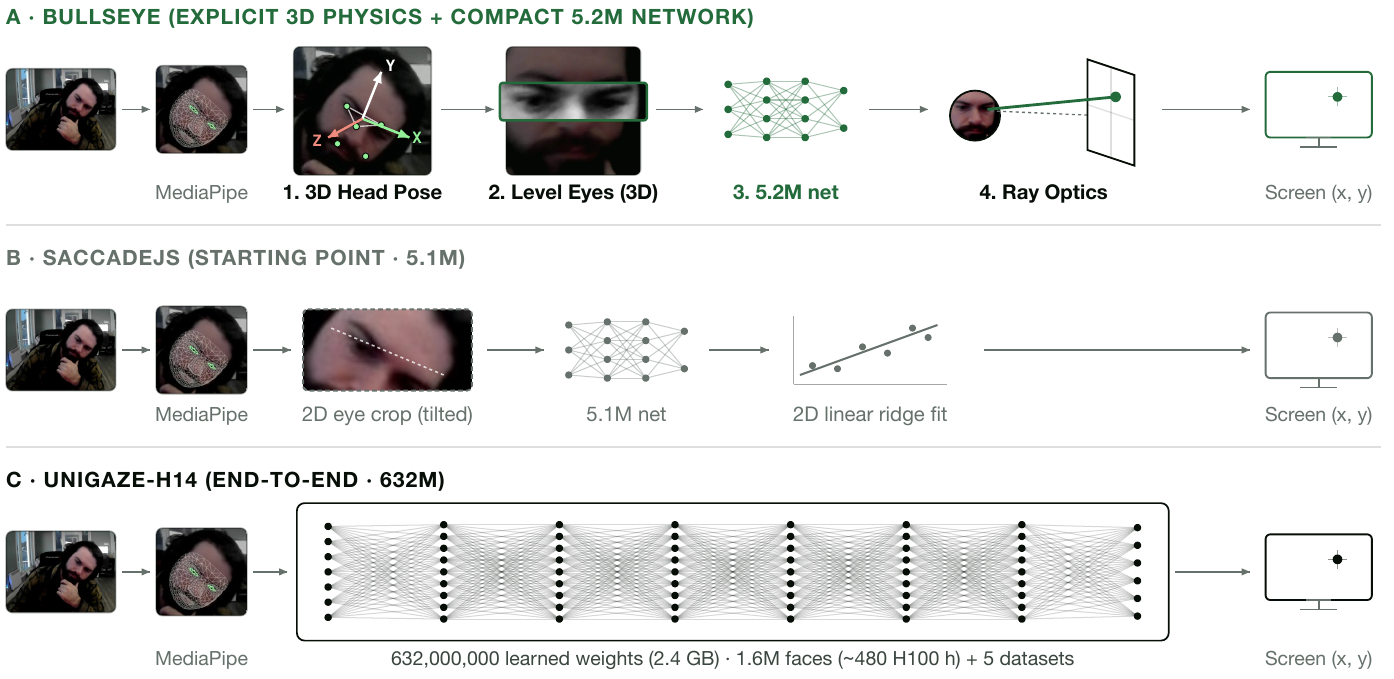}
\caption{An overview of \modname\ (top row) with comparisons to SaccadeJS, a hybrid neural-geometric approach that we build upon, and UniGaze, an end-to-end neural network approach. The explicit design of \modname\ leads to a much more lightweight, portable tool than UniGaze, and the additional structured elements of \modname\ make it more performant on benchmark tasks, and easier to calibrate, than SaccadeJS and other recent models.}
\label{fig:mod}
\end{figure}

In this paper, we establish a new state of the art for lightweight in-browser eye-tracking with \textbf{\modname} (\cref{fig:mod}A), a hybrid geometric--neural eye-tracking tool that supports privacy-preserving federated learning. \modname\ uses explicit 3D geometry to estimate head pose from face landmarks (\cref{sec:pose}) and rotate a virtual camera to level the eyes (\cref{sec:strip}). The primary neural component is a 5.19M-parameter eye-strip model, initialized from the network used by SaccadeJS \citep{saccadejs} and fine-tuned on about \stat{20 minutes of video (6,472 frames)} from one person (\cref{sec:base}). For mapping a gaze direction to a screen point, \modname\ relies on an interpretable 13-parameter optical model that can be calibrated with \stat{as few as five} targets (\cref{sec:screen}), paired with an optional two-mode fixation/saccade temporal filter (\cref{sec:filter}).

\modname\ improves with privacy-preserving federated learning: for each new user, we train a 183\,KB--485\,KB LoRA \citep{hu2022lora} locally in WebAssembly right inside the browser, and no video or face pixels leave their computer. Aggregating these anonymous adapters across \stat{five} groups of human participants reduced median error on our stress tests from \stat{6.10 to 5.27\,cm} (\cref{sec:adapt}). The version of \modname\ that we release incorporates the LoRAs from these \stat{five} participant waves (adding a sixth did not help).

In addition, we show that \modname\ can be calibrated very efficiently. In head-to-head comparisons with SaccadeJS, \modname\ achieves lower errors with fewer calibration examples and proves more robust to head tilt  (\cref{sec:calibration}). This has important practical consequences: participants spend less time in the calibration phase and can tilt their heads more freely.

On the MPIIFaceGaze \citep{zhang2019mpiigaze} and ETH-XGaze \citep{zhang2020ethxgaze} benchmarks, \modname\ outperforms both WebEyeTrack \citep{davalos2025webeyetrack} and SaccadeJS \citep{saccadejs} at every calibration budget, and most decisively with few targets (\cref{sec:benchmarks}). It does trail UniGaze-B16 \citep{qin2025unigaze} in these evaluations, but that model has \stat{86M parameters} (\stat{172\,MB on disk}) and thus does not reliably deploy in-browser. In our experiments (\cref{sec:calibration}), UniGaze-B16 has a successful per-session deployment rate of only \stat{31\%}, which makes it very challenging to use in real-world experiments. By contrast, \modname's successful deployment rate is 100\%.

We think \modname\ represents an increasing shift in AI toward hybrid designs that blend neural networks with more structured, explicit components \citep{baker2019workshop,karniadakis2021physics}. In the past, these approaches have been difficult to create and evaluate, because the space of potential designs is enormous. This tilted the playing field towards end-to-end neural networks, which tend to have simple designs but are data-intensive to train and expensive to use. The rise of agent-driven scientific exploration is changing the cost-benefit calculations here, because agents remove many of the practical burdens of iterative improvement at the system level. The current structure of \modname\ is the result of extensive agent-based exploration, and many of its advancements trace to discoveries made by these agents with high-level guidance from us concerning project goals and performance targets.

We release \modname\ as an open-source, open-weights tool, under 
a permissive open-source license, to enable others to collect high-quality eye-tracking data in a privacy-preserving way: \url{https://github.com/bigspinai/bullseye}

\section{Related work}

\begin{table*}[tp]
  \centering
  \setlength{\tabcolsep}{4pt}
  \begin{tabular}{lrrccc}
    \toprule
    Tracker & Params & Size   & Browser & Zero-video & License \\
            &        & (disk) & run rate & on-device FL & \\
    \midrule
    WebEyeTrack & 0.16M & 0.89\,MB & High & No & MIT \\
    SaccadeJS 1.0 & 5.13M & $\approx$10.00\,MB & 100\% & No & MIT \\
    \textbf{\modname} & \textbf{5.19M} & \textbf{10.27\,MB} & \textbf{100\%} & \textbf{Yes} & \textbf{MIT/Apache} \\
    UniGaze-B16 & 86.00M & 172.00\,MB & 31\% & No & Non-comm. \\
    UniGaze-H14 & 632.00M & 2,400.00\,MB & Impractical & No & Non-comm. \\
    \bottomrule
  \end{tabular}
  \caption{A comparison of \modname\ with other prominent eye-tracking tools. \modname\ is comparable in terms of system demands to SaccadeJS and WebEyeTrack, but it outperforms them in our benchmark evaluations (\cref{sec:benchmarks}) and supports federated learning (FL; \cref{sec:adapt}). The larger UniGaze models are highly accurate but difficult to deploy and have licenses that do not allow commercial use. While WebEyeTrack does not support FL, it does support on-device personalization. See \cref{sec:calibration} for details on the browser run rate experiments.}
  \label{tab:efficiency}
\end{table*}

\subsection{Camera-based eye-tracking}

Camera-based eye-tracking has long been a focus of research and technology development in AI, and it remains a challenging and important benchmark task for the field \citep{hansen2010eye,cheng2024appearance}. While some approaches rely entirely on explicit geometry \citep{wood2014eyetab}, most have learned components. TurkerGaze \citep{xu2015turkergaze} and WebGazer \citep{papoutsaki2016webgazer} use classical machine learning, whereas \citet{krafka2016eye}, \citet{valliappan2020accelerating}, and \citet{qin2025unigaze} adopt end-to-end neural networks. In addition, camera-based eye-tracking was an early success for neural network modeling in general \citep{baluja1993nonintrusive}.

A number of recent approaches rely on a mix of explicit components and machine learning components, as we do for \modname. WebEyeTrack \citep{davalos2025webeyetrack} is perhaps closest to ours: it adopts an explicit geometric model for head pose and image normalization, and a 0.16M-parameter CNN encoder + MLP then maps from images to screen positions. WebEyeTrack is smaller than \modname\ due to its tiny neural network component, but it is behind \modname\ on benchmark tasks, especially ETH-XGaze (\cref{sec:benchmarks}). SaccadeJS \citep{saccadejs} is another clear precedent for \modname; it uses MediaPipe landmarks to cut out an eye-crop image, and then it asks a small neural network plus a small ridge regressor to handle the rest of the mapping to screen positions. For \modname, we perform head pose estimation and eye leveling before neural network processing and adopt an explicit optical model for the final mapping to screen positions.

There is also an extensive literature on how to validate camera-based eye-tracking models \citep{yang2021webcam,wisiecka2022comparison,slim2023moving,saxena2024deep,vandercruyssen2024validation,kaduk2024webcam}. We have sought to incorporate best practices from this literature for our own experimental evaluations (\cref{sec:experiments}).

\subsection{Hybrid architectures}

\modname\ is a hybrid architecture that draws directly on ideas from scientific machine learning (SciML; \citealt{baker2019workshop,karniadakis2021physics}). The idea is to describe a system with explicit scientific models -- such as differential equations or agent-based simulations -- and rely on machine learning only where the exact rules are unknown \citep{psichogios1992hybrid,rackauckas2020universal} or where running the full simulation would be too slow \citep{kasim2022building,lamperti2018agent}. Other closely related instances of this design philosophy include neurosymbolic architectures \citep{garcez2023neurosymbolic,chaudhuri2021neurosymbolic}, foundation model programming \citep{khattab2024dspy,khattab2024building,nie2025resource}, and coding agent harness design \citep{yang2024sweagent,wang2025openhands,fan2026empirical}.

\section{\modname}

\modname\ takes the form of a hybrid geometric–neural design, as depicted in \cref{fig:mod}A. The guiding insight is that, by expressing the eye-tracking problem as a pipeline of explicit and neural components, we obtain a solution that is lightweight, highly performant, quick to calibrate, and easily customized.

\Cref{tab:efficiency} compares \modname\ against a selection of other prominent eye-tracking approaches. While \modname\ is larger on disk than both SaccadeJS and WebEyeTrack, all three are compact enough to run in the browser. As we see in \cref{sec:experiments}, \modname\ has a robust federated learning story (\cref{sec:adapt}), can be calibrated efficiently even with noisy data (\cref{sec:calibration}), and outperforms SaccadeJS and WebEyeTrack in benchmark evaluations (\cref{sec:benchmarks}). The larger UniGaze models are much more difficult to run in a browser, and their licenses do not permit commercial use.

\Cref{tab:components} provides an overview of the core components of \modname, tracking which use explicit geometry and which are learned. In the following subsections, we review these components in detail.

\begin{table*}[t]  
  \centering
  \small
  \begin{tabular}{>{\raggedright\arraybackslash}p{0.29\linewidth}
                  >{\raggedright\arraybackslash}p{0.23\linewidth}
                  >{\raggedright\arraybackslash}p{0.14\linewidth}
                  >{\raggedright\arraybackslash}p{0.22\linewidth}}
    \toprule
    Component & Kind & Parameters & When fitted \\
    \midrule
    MediaPipe Face Landmarker & Pretrained network, used as is & $\approx$1.3M
    & -- \\[1ex]
    3D head pose (\S\ref{sec:pose}) & Explicit geometry & 0 & -- \\
    Eye-strip rendering (\S\ref{sec:strip}) & Explicit geometry & 0 & -- \\
    Eye-strip network (\S\ref{sec:network}) & Learned & 5.19M (3.58M fine-tuned) & Offline; per user via WASM FL (\S\ref{sec:adapt}) \\
    Gaze-to-screen model (\S\ref{sec:screen}) & Explicit physics & 13 per user & Calibration, as few as 5 targets \\
    Residual correction (\S\ref{sec:screen}) & Learned (ridge regression) & per user & Only with $\geq 30$ targets, eval only \\
    Temporal filter (\S\ref{sec:filter}) & Explicit state-space model & fixed & -- \\
    \bottomrule
  \end{tabular}
  \caption{Overview of \modname's components. The parameter count for the MediaPipe Face Landmarker has not been announced, so we estimate it from the two TFLite models we use (face detector 0.23\,MB and landmark detector 2.55\,MB; blendshapes unused). Most of the components are explicit, allowing a compact neural network to handle the pixel-to-gaze mapping. The eye-strip network is the target of LoRA-based federated learning, and the gaze-to-screen model is the target of calibration. The temporal filter is optional, and we currently employ residual correction only in our experiments, not during live tracking.}
  \label{tab:components}
\end{table*}

\subsection{Facial landmark detection via MediaPipe}\label{sec:mediapipe}

Our pipeline begins with the MediaPipe Face Landmarker \citep{kartynnik2019realtime,ablavatski2020realtime}, which has components for face detection (BlazeFace short-range; \citealt{bazarevsky2019blazeface}), landmark placement, and facial expression scoring. We use only the first two components and make no modifications to them. Given an RGB webcam frame, 
the Face Landmarker (running in single-face mode) extracts \stat{478} normalized facial landmarks, including the iris centers. These are scaled to pixel coordinates. We also include a frame filter: frames are skipped when no face is found or when either eye is closed (eye-aspect ratio \citep{soukupova2016blink} below \stat{0.15}). Different subsets of these landmarks are used by subsequent stages of the pipeline: \stat{12} for the frame filter, \stat{6} for head pose (\cref{sec:pose}), \stat{6} to frame the eye strip (\cref{sec:strip}), and \stat{23} for geometry features that complement the eye strip (\cref{sec:strip}).

\subsection{3D head pose}\label{sec:pose}

Whereas SaccadeJS maps directly from MediaPipe representations to an eye crop representation (\cref{fig:mod}B), we first handle head movement separately (\cref{fig:mod}A), using the generic 3D face model of ETH-XGaze \citep{zhang2020ethxgaze}. This is a preliminary step towards leveling the eyes (\cref{sec:strip}).

We use \stat{six} points from ETH-XGaze's generic face model and seek to map them to the six detected landmarks that define head pose: the four eye corners and two nostril corners, as extracted by Face Landmarker. To do this, we estimate the rotation $R_h$ and translation $\mathbf{t}_h$ that place the face model in the camera's frame so that these six points project onto the six detected landmarks. This is a Perspective-$n$-Point (P$n$P) problem. We solve it by Levenberg--Marquardt minimization of the reprojection error \citep{levenberg1944method,marquardt1963algorithm}, starting from the previous frame's pose or, when none is available, from a weak-perspective estimate.

P$n$P requires the camera's intrinsics -- its focal length and principal point -- to convert pixel positions into viewing directions. Browsers do not report these values, so we assume a distortion-free pinhole camera with the principal point at the image center and a focal length of \stat{0.88 times the longer image side}. This defines a horizontal field of view of about $59^{\circ}$ for a landscape frame. Frames whose estimated face center is \stat{nearer than 12\,cm or farther than 200\,cm} are dropped.

The gaze origin $\mathbf{c}$ is the face center as defined by ETH-XGaze. With the face model placed at the estimated pose, $\mathbf{c}$ is the midpoint between the centroid of the four eye corners and the centroid of the two nose corners.

A single camera cannot measure distance on its own, so we initially anchor our measurements to the generic face model of ETH-XGaze. Calibration corrects these measurements for each user (\cref{sec:screen}).

\subsection{Eye-strip rendering}\label{sec:strip}

Our next component is eye-leveling, as a preprocessing step for the neural network. This is a key architectural contrast with both SaccadeJS and UniGaze. SaccadeJS crops a 2D pixel bounding box around the eyes, which stays tilted whenever the head rolls, leading to large errors; \modname\ is considerably more robust here (\cref{sec:calibration}). UniGaze seeks to handle the entire face-to-gaze mapping with a neural network; this requires a much larger network (\cref{tab:efficiency}), which is a substantial obstacle to reliable in-browser use (\cref{sec:calibration}).

For \modname\ we produce a compact, normalized representation consisting of two components: (1) a tightly framed, roll-canceled, illumination-normalized 36 $\times$ 144 grayscale binocular eye strip and (2) two compact vectors of explicit facial-geometry cues. 

To create the normalized eye strip, we define a virtual camera that points at the face center. To do this, we adopt the rotation procedure of \citet{sugano2014learning} and \citet{zhang2018revisiting}, but we frame the window from eye landmarks instead of normalizing distance. This camera's horizontal axis is aligned with the head's horizontal axis $\mathbf{h}_x$, the first column of $R_h$:
\begin{equation}
  \label{eq:virtual-camera}
  \begin{gathered}
    \hat{\mathbf f}=\frac{\mathbf c}{\|\mathbf c\|},\qquad
    \hat{\mathbf d}=\frac{\hat{\mathbf f}\times\mathbf h_x}{\|\hat{\mathbf f}\times\mathbf h_x\|},\qquad
    \hat{\mathbf r}=\hat{\mathbf d}\times\hat{\mathbf f},\qquad
    R_N=[\hat{\mathbf r}\;\;\hat{\mathbf d}\;\;\hat{\mathbf f}]^\top.
  \end{gathered}
\end{equation}
In this frame, head roll and the perspective skew from an off-center camera are removed before the network is given any pixels. This allows us to render only the eyes. To do this, we place a 36 $\times$ 144 grid of rays on the virtual camera's image plane, spanning a padded window around \stat{six} of the MediaPipe landmarks around the eyes, and then we map each ray back into the real camera with $R_N^\top$ and sample grayscale intensities bilinearly. A final post-processing step equalizes local contrast with CLAHE \citep{pizer1987clahe}. The result is a leveled view of the eyes.

For the explicit facial-geometry cues, we compute two vectors of geometric features from \stat{23} MediaPipe landmarks, including the two iris centers \citep{ablavatski2020realtime}. Most features use the landmarks' positions in the virtual camera's image plane, normalized by the distance between the two eye centers (the midpoints of each eye's corners). The vector $\boldsymbol{\phi}_{\text{geo}}\in\mathbb R^{56}$ encodes iris position within the eye, how open and foreshortened each eye is, and the overall layout and orientation of the face. The vector $\boldsymbol{\phi}_{\text{cue}}\in\mathbb R^{7}$ repeats the eye-openness and foreshortening features and adds the roll angle removed by the virtual camera.

\subsection{Eye-strip network}\label{sec:network}

\begin{figure}[tp]
    \centering
    \includegraphics[width=1\linewidth]{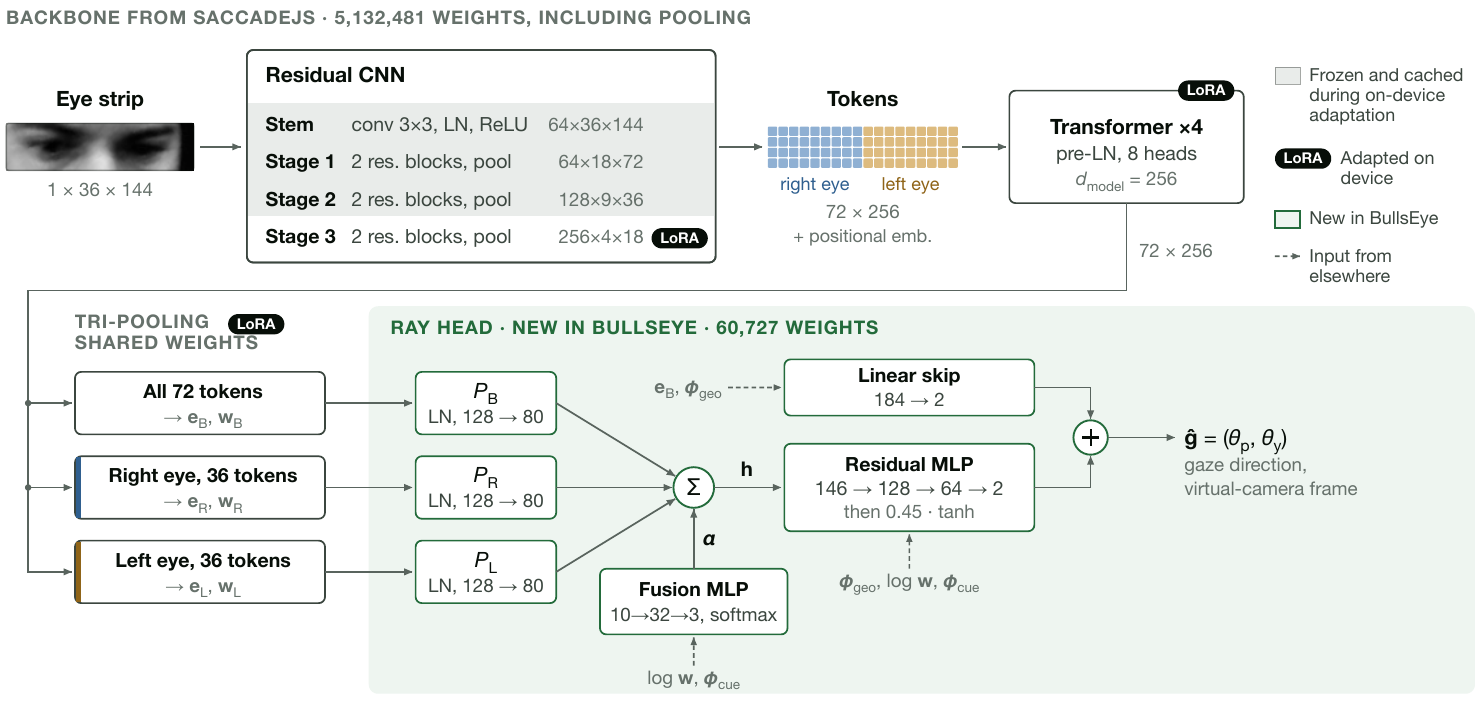}
    \caption{Eye-strip network architecture for \modname. The stages leading up to the ray head are borrowed from SaccadeJS \citep{saccadejs}. However, the explicit geometry components that precede this stage ensure that the input image is always a level eye strip, whereas SaccadeJS network inputs are closer to raw eye crops (\cref{fig:mod}B). In addition, we add the LoRA parameters as part of federated learning (\cref{sec:adapt}), and our ray head creates a predicted gaze direction that is the input to our gaze-to-screen component (\cref{sec:screen}).}
    \label{fig:eystriparch}
\end{figure}

\subsubsection{Network structure}\label{sec:struc}

Our eye-strip model builds upon the trained network of SaccadeJS. \Cref{fig:eystriparch} provides an overview of its design, with the pieces of this component that are new to \modname\ highlighted in the green panel.

\paragraph{Initial encoding (from SaccadeJS)}
Given an eye strip representation (\cref{sec:strip}), the model applies a residual CNN to create a 4 $\times$ 18 grid of 256-dimensional features. These features are combined with learned positional embeddings and passed through a four-layer pre-LayerNorm \citep{xiong2020layernorm} Transformer encoder with 8 heads \citep{Vaswani+2017}. Attention pooling with a single learned query then summarizes the 72 tokens.

\paragraph{Tri-pooling (from SaccadeJS)} 
Columns 0--8 of the token grid cover the right eye and columns 9--17 the left. We apply the same pooling query three times: to all 72 tokens and to each eye's 36 tokens. This yields one binocular and two monocular embeddings, $\mathbf{e}_{B}, \mathbf{e}_{R}, \mathbf{e}_{L} \in [-1,1]^{128}$, each with a reliability score $w_{j} \in (0, 1)$.

\paragraph{Ray head (new to \modname)}
The ray head layer-normalizes the three pooled embeddings ($\tilde{\mathbf e}_j = \mathrm{LN}(\mathbf e_j)$) as well as the geometric vector $\tilde{\boldsymbol{\phi}}_{\text{geo}} = \mathrm{LN}(\boldsymbol{\phi}_{\text{geo}})$. Each $\tilde{\mathbf e}_j$ is then projected into an 80-dimensional space via a dedicated layer $P_j$ (a projection with layer norm and a SiLU activation) and fused with weights computed from the reliability scores $\mathbf{w}$ and geometric cues $\boldsymbol{\phi}_{\text{cue}}$:
\begin{equation}
  \label{eq:fusion}
  \begin{gathered}
    \mathbf h=\sum_{j\in\{B,R,L\}}\alpha_j\,P_j(\tilde{\mathbf e}_j),\qquad
    \boldsymbol\alpha=\operatorname{softmax}\!\big(\mathrm{MLP}([\log\mathbf w,\ \boldsymbol\phi_{\text{cue}}])\big).
  \end{gathered}
\end{equation}
This lets the network down-weight an eye that is, for example, occluded or strongly foreshortened at large yaw.

As in ETH-XGaze \citep{zhang2020ethxgaze} and UniGaze, the predicted gaze direction is given as two angles, pitch and yaw, $\hat{\mathbf g}=(\hat\theta_p,\hat\theta_y)$, measured in the virtual-camera frame. To create~$\hat{\mathbf g}$, a two-layer residual MLP takes the concatenated vector $\mathbf h_r = [\mathbf h,\ \tilde{\boldsymbol\phi}_{\text{geo}},\ \log\mathbf w,\ \boldsymbol\phi_{\text{cue}}]$ and adds a bounded correction (via a zero-initialized final linear layer $\mathrm{head}_{\text{res}}$) to a direct linear skip from $[\tilde{\mathbf e}_B,\ \tilde{\boldsymbol\phi}_{\text{geo}}]$:
\begin{equation}
  \label{eq:rayhead}
  \hat{\mathbf g}=W_{\text{skip}}[\tilde{\mathbf e}_B,\tilde{\boldsymbol\phi}_{\text{geo}}]+0.45\tanh\!\big(\mathrm{head}_{\text{res}}(\mathbf h_r)\big).
\end{equation}
In total, the network has 5.19M weights: 5.13M in the SaccadeJS backbone and 60.7K in the ray head.

\subsubsection{Base training}\label{sec:base} 

Starting from SaccadeJS weights (which are MIT-licensed), we freeze the early CNN (Stem--Stage 2 in \cref{fig:eystriparch}; 0.67M parameters) and the attention input projections, pooling key/value projections and positional embeddings (0.94M), and fine-tune the remaining 3.58M weights: Stage 3, the Transformer output and feed-forward layers, pooling, and the ray head. The training data are quite minimal: roughly 20 minutes of webcam video with varied head poses from one person (\stat{6,472 frames across 7 sessions}), augmented by re-rendering each eye strip from randomly rotated virtual cameras and by adding synthetic eyeglasses.
  
\subsubsection{In-browser federated learning}\label{sec:fl} 

To adapt across diverse people, webcams, and eyeglasses without collecting video, each user's browser caches features from the frozen CNN (Stem--Stage 2) and trains a rank-4 LoRA in JavaScript on Stage 3, every Transformer projection, and the pooling projections. The heavy-duty matrix operations are handled by a custom 15.7 KB WebAssembly SIMD kernel. We also found experimentally that it was productive, in the later phases of federated learning (\cref{sec:adapt}), to raise the LoRA rank to 8 and to train the full ray head directly. Zero video or face pixels ever leave the browser. Our server-side aggregation uses trust-region damped FedAdam \citep{reddi2021adaptive} and merges the result directly into the base weights.

\subsection{Gaze-to-screen model}\label{sec:screen}

To map the predicted gaze direction $\hat{\mathbf g}=(\hat\theta_p,\hat\theta_y)$ to a point on the screen, we mostly follow standard techniques \citep{cheng2024appearance}, but we add a rich prior to the calibration model to efficiently calibrate \modname\ for individual users without touching the eye-strip network.

Our per-user forward model has parameters $\mathbf p\in\mathbb R^{13}$:
\begin{equation}
\mathbf{p} = 
\big[%
\underbrace{\boldsymbol{\omega}_s \in \mathbb{R}^3}_{\text{screen rot.}},%
\underbrace{\mathbf{t}_s \in \mathbb{R}^3}_{\text{camera mount}},%
\underbrace{\mathbf{b} \in \mathbb{R}^2}_{\text{optical-axis}}, %
\underbrace{\lambda \in \mathbb{R}}_{\log\text{\,depth scale}},%
\underbrace{\mathbf{a} \in \mathbb{R}^2}_{\text{angular gain}},%
\underbrace{\mathbf{k}\in \mathbb{R}^2}_{\text{odd-cubic optics}}%
\big].
\end{equation}
The six parameters $\boldsymbol\omega_s$ and $\mathbf t_s$ define the camera--screen geometry: $\omega_{s}$ gives the screen's pose relative to the camera (in radians), and $t_{s}$ defines the position of the screen's center relative to the camera (in mm). The remaining seven parameters define the person: $\mathbf b$ is an offset that absorbs the angle between the eye's optical and visual axes, $\lambda$ is a scalar that corrects the depth error that comes from using a generic face model, $\mathbf{a}$ is a gain, and $\mathbf k\in\mathbb R^2$ is an odd cubic term that corrects the nonlinear response at large angles.

The model first corrects the angles
\begin{equation}
  \label{eq:angular}
  \tilde{\mathbf g}=\mathbf a\odot\hat{\mathbf g}+\mathbf b+\mathbf k\odot\hat{\mathbf g}^{\odot 3}
\end{equation}
and then casts a ray from the gaze origin $\mathbf{c}$ and intersects it with the plane of the screen to produce a predicted screen point $\hat{\mathbf{s}}$:
\begin{equation}
  \label{eq:intersect}
  \begin{gathered}
    \mathbf d=-R_N^\top\mathbf v(\tilde{\mathbf g}),\qquad \mathbf o=e^{\lambda}\mathbf c,\qquad
    \mathbf o_s=R_s^\top(\mathbf o-\mathbf t_s),\qquad \mathbf d_s=R_s^\top\mathbf d,\\
    \hat{\mathbf s}=\mathbf o_{s,xy}-\frac{o_{s,z}}{d_{s,z}}\,\mathbf d_{s,xy}.
  \end{gathered}
\end{equation}
Here $\mathbf v(\cdot)$ converts the gaze direction to a unit vector and $R_{s}$ is the result of converting the screen rotation $\omega_{s}$ to a rotation matrix using Rodrigues' rotation formula.

\paragraph{Calibration}
\modname\ can be calibrated very efficiently. The user fixates $K$ targets $\mathbf{s}_k$ on the screen, and we fit $\mathbf{p}$ by maximum a posteriori estimation using a weighted least-squares objective,
\begin{equation}
  \label{eq:calibration}
  \hat{\mathbf p}=\arg\min_{\mathbf p}\ \sum_t\big\|\hat{\mathbf s}_t(\mathbf p)-\mathbf s_{k(t)}\big\|^2_{W}-\log\pi(\mathbf p),
\end{equation}
where $W$ gives every target equal weight and down-weights outlier frames. The rich prior $\pi$ is what enables efficient calibration. $\pi$ is centered on the average value for all past users and given a block-diagonal structure that links the camera--screen parameters ($\omega_{s}, \mathbf{t}_{s}$) to each other, and links the person parameters ($\mathbf b, \lambda, \mathbf a, \mathbf k$) to each other, but it does not link the two groups, to ensure robustness against spurious features of the camera mount leaking into our estimates of the person's eye gaze. (For additional details, see \cref{app:calibration}.)

The person block of $\pi$ is Gaussian, whereas the camera--screen block has a heavy-tailed Student-$t$ prior ($\nu=2$) on each of the six decorrelated camera--screen coordinates to ensure that atypical setups (e.g., an external webcam mounted at an angle) are not pulled toward the population mean. 

In our experimental evaluations, the prior's hyperparameters are estimated by Normal--Inverse--Wishart empirical Bayes using strict leave-one-person-out splits (strictly disjoint from the test participant). \stat{For external benchmarking (\cref{sec:benchmarks}), we instead use a diagonal prior centered on physical defaults, which uses no participant data.}

We solve \eqref{eq:calibration} by iteratively reweighted Levenberg--Marquardt. Because of the prior, as few as 5 targets (under 10 seconds of video) are enough. A Laplace approximation at $\hat{\mathbf p}$ gives a predictive covariance and 90\% credible radius $r_{90}$ for every frame, which can be used to flag unreliable predictions. 

When we have 30 or more calibration targets, we can add a ridge regression on the geometric residuals. This takes as inputs the network's binocular embedding and the ray head's last hidden layer, plus the gaze angles, ray direction, face position, and head rotation. This is enabled only when it lowers the cross-validated error by at least 5\% (5-fold cross-validation, with folds split by target). At present, we run this ridge regression only in experimental evaluations, not in live eye-tracking.

\Cref{app:calibration-exp} seeks to assess which parts of this calibration matter. The results suggest that the prior is what makes calibration with few targets work: with three targets, it roughly halves the error of a fit without it, and its benefit disappears by about 15 targets. With many targets, the 13-parameter model levels off, while the ridge regression keeps improving. Fine-tuning the network for each user with LoRA helps only at intermediate budgets ($K=9$--30), and, unlike the prior, it requires weight updates, which can bring deployment challenges (\cref{sec:calibration}).

\subsection{Temporal filter}\label{sec:filter}

Human gaze alternates between low-velocity fixations (the eye holds still on one spot for a few hundred milliseconds) and fast saccades (the eye jumps to a new spot in a few tens of milliseconds). Standard smoothing techniques (e.g., averaging each frame with the last few frames) cannot simultaneously deal with both sources of movement: heavy smoothing introduces problematic lag during saccades, and light smoothing leads to wobbly gaze estimates during fixations. 

To handle this tension, we track the screen point and its velocity using a two-mode interacting multiple model (IMM) filter \citep{blom1988imm}. The fixation mode is a random walk on position with small diffusion (velocity held at 0); the saccade/pursuit mode is a damped constant-velocity model with large process noise. Noise levels are set in degrees of visual angle and converted to screen millimeters using the viewer's estimated distance. The filter is optional; by default, \modname\ reports unfiltered positions.

\section{Experiments}\label{sec:experiments}

We now review our primary experimental evaluations. We first establish that our approach to federated learning leads to improvements (\cref{sec:adapt}). These experiments in fact deliver our primary \modname\ release, which incorporates LoRAs from \stat{five} waves of human participants. We then report on a head-to-head comparison of \modname\ with SaccadeJS and UniGaze in real-world deployment and calibration settings, finding that \modname\ deploys successfully in 100\% of our experimental sessions. We also find that \modname\ calibrates with fewer targets, and is more robust to head tilt, than SaccadeJS (\cref{sec:calibration}). Finally, we report on benchmark evaluations in which \modname\ emerges as the best of the lightweight options (\cref{sec:benchmarks}).

\subsection{Federated learning for fine-tuning}\label{sec:adapt}

\begin{figure}[tp]
\centering
\includegraphics[width=1\textwidth]{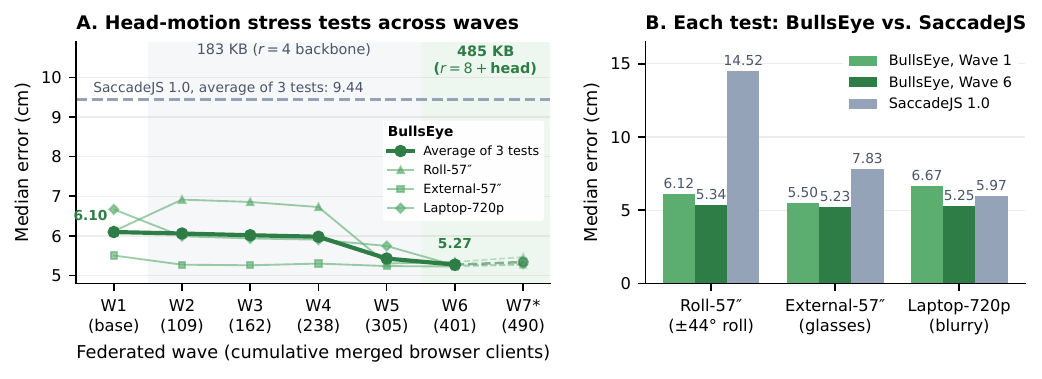}
\caption{\textbf{(A)} Fixed-benchmark progression across \stat{six} live zero-video Prolific federated-learning waves (cumulative merged browser clients in parentheses), using our suite of stress tests to track performance. Wave~1 uses the base model. Waves 2--5 use a rank-4 LoRA, and Wave~6 uses a rank-8 LoRA and also trains the entire ray head. Wave~7* merges the sixth cohort's adapters but no cohort used it. We see improvements through Wave~6, and then a slight regression in Wave~7. This leads us to release the Wave~6 model. \textbf{(B)} A comparison with SaccadeJS on the three stress tests. Even Wave~1 of \modname\ has lower error than SaccadeJS in two of the three tests, and Wave~6 has lower error in all three.}
\label{fig:federated}
\end{figure}

As discussed in \cref{sec:fl}, \modname\ supports privacy-preserving federated learning. We now present experimental evidence that such learning leads to improvements. 

\paragraph{Data}
We conducted a series of \stat{six} human-subjects studies on the crowdsourcing platform Prolific, each with disjoint cohorts, totaling \stat{671} participants in all. In these studies, participants completed a short, wordless calibration phase and then performed \stat{a range of tasks involving website homepages}. We estimate that \stat{32--42\%} of the participants wore glasses during the study. 

\paragraph{Learning}
Wave~1 used our base model. For subsequent waves, quality-gated FP16 LoRA deltas from all previous waves were merged server-side into the weights and served to the current cohort. (Each rank-4 update has 93,696 parameters; see \cref{sec:fl} for details.) \stat{In Wave 6}, we expanded the adapter to rank-8 and trained the full 60.7K-parameter ray head as well (248,119 parameters; see \cref{sec:fl}). Server-side aggregation uses trust-region damped FedAdam  with $\tau = 0.01$ and $2\times$ eyeglass up-weighting. The total number of merged adapters across all cohorts was \stat{490}.

\paragraph{Assessment}
As part of developing \modname, we created three stress tests: %
\dataset{Roll-57$^{\prime\prime}$} used a 57-inch curved display and involved head motion up to $\pm 44^{\circ}$ roll (\stat{259 images}), %
\dataset{External-57$^{\prime\prime}$} used a 57-inch curved display and the participant wore glasses (\stat{542 images}), and %
\dataset{Laptop-720p} used a blurry 720p laptop webcam (\stat{620 images}). We used this suite to track progress across our participant waves, because one of our primary goals is an eye-tracker that is robust to a wide range of different settings. These datasets are also disjoint from the ones used in the next two subsections, ensuring a clear split between development and testing.

\paragraph{Results}
\Cref{fig:federated}A summarizes our core findings: Each wave from 2 to 6 lowers the average error of the previous one. Wave 7 reversed this trend. We therefore use the Wave~6 model in our release version of \modname.

\Cref{fig:federated}B provides a more granular breakdown and includes a comparison with SaccadeJS on our stress tests. Even \modname\ Wave 1 has lower median error than SaccadeJS in two of the three tests, and Wave~6 provides lower error across all three.

\subsection{Deployment and calibration}\label{sec:calibration}

Our central goal for \modname\ is to release a tool that is effective in real-world scenarios. We now report on an experiment that seeks to engage with two critical aspects of such deployments: successful in-browser usage and fast, robust calibration.

\paragraph{Human study}
For this work, we conducted a human-subjects study on Prolific in which participants played a game called ``Head Pilot Hoops'', in which they looked at hoops on screen while adopting different postures: upright, moderate tilt, steep tilt, and gentle rocking. The study had \stat{60} participants, of whom \stat{55} completed the game. During calibration, participants looked at a total of 128 hoops, and during testing they looked at a total of 6 blocks of 8 hoops. During each session, the page saved webcam snapshots, and we attempted to run each model (\modname, SaccadeJS, and UniGaze-B16) and to complete LoRA fine-tuning. For additional details on the study, see \cref{app:deploystudy}.

\begin{figure}[tp]
    \centering
    \includegraphics[width=0.5\linewidth]{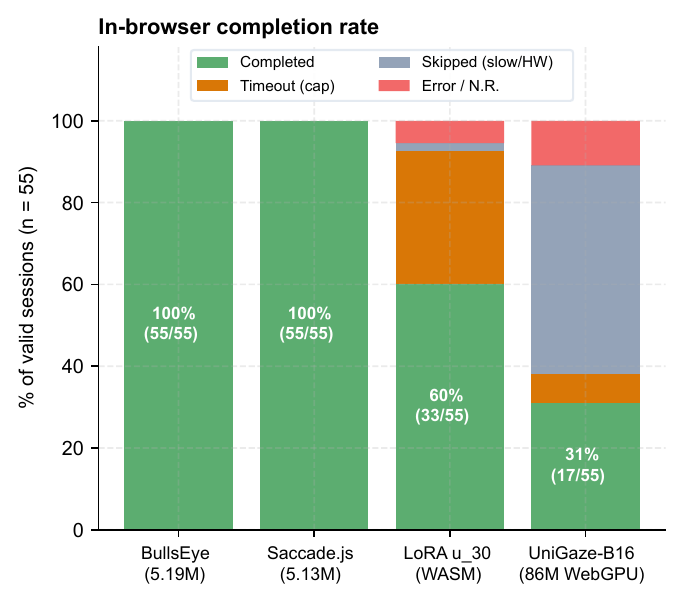}
    \caption{In-browser completion rates in our deployment and calibration study ``Head Pilot Hoops'' (\cref{sec:calibration}). Both \modname\ and SaccadeJS were always successful, whereas UniGaze-B16 rarely was, \stat{usually because the user's machine failed to meet the prerequisites for running WebGPU}. In the study, LoRAs were run on the data from the 30 upright calibration hoops (``\texttt{u_30}''). Their success rate was 60\%, which affects only the number of adapters we can collect for federated learning. Our calibration is handled by a separate 13-parameter model (\cref{sec:screen}). ``WASM'' refers to WebAssembly, which runs LoRA.}
    \label{fig:deployment}
\end{figure}

\paragraph{In-browser deployment results}
\Cref{fig:deployment} summarizes the success rate for each model when it was run on saved webcam snapshots during the session. Both \modname\ and SaccadeJS ran successfully in 100\% of sessions (55/55), whereas UniGaze-B16 ran successfully in only 31\% (17/55). \stat{The majority of the failures came from a determination that the user's machine did not have sufficient resources to run WebGPU.}

We also report the success rate for running LoRA adapters: \stat{60\% (33/55)} returned a result. This is lower than we would like, though it is not critical for the success of \modname, since calibration does not involve LoRAs at all (\cref{sec:screen}), and so this primarily affects our capacity to do federated learning (\cref{sec:adapt}).

\begin{figure}[tp]
    \centering
    \includegraphics[width=1\linewidth]{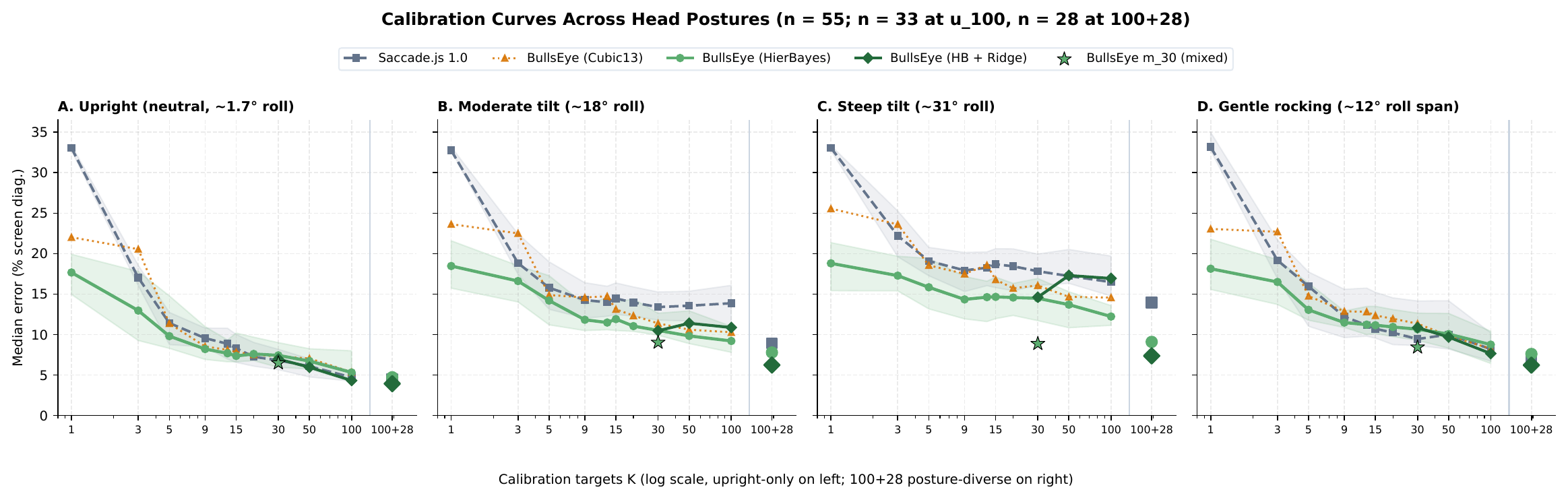}
    \caption{Calibration results from the ``Head Pilot Hoops'' study. \modname\ is especially effective in the low-data and very high data regimes, and in cases of moderate and steep head tilt. Cubic13 is the 13-parameter calibration model without the learned prior, and HierBayes uses the learned prior, as described in \cref{sec:screen}. (This is the default setting in our code release.) HB + Ridge adds the evaluation-only ridge ($\geq 30$ targets). The star is $K = 30$ targets mixing upright and tilted poses, which leads to better results than $K$-matched experiments with only upright poses and even outperforms larger $K$ in some cases.}
    \label{fig:calibration-results}
\end{figure}

\paragraph{Calibration results}
\Cref{fig:calibration-results} summarizes the calibration results from the ``Head Pilot Hoops'' study. We compare SaccadeJS with \modname\ under various approaches to calibration. UniGaze was not successful in enough sessions to be included straightforwardly in this comparison (\cref{fig:deployment}). However,  \cref{app:unigazecal} provides results on the subset of  sessions in which all three ran.

\modname\ is especially effective where the number of calibration targets $K$ is small, and it is also the winner where $K$ is largest (100+28). In addition, with the hierarchical Bayesian fit, \modname\ has lower error in the moderate and steep tilt scenarios, for all $K$. This is a welcome result for study designers, since it means that participants can move around somewhat more freely. That said, all of the eye-trackers perform best for upright poses (panel~A vs.~the rest). 

The plots also teach an interesting secondary lesson about \modname: it benefits from a calibration phase that includes data from a variety of poses (the star in each panel). For the same budget of $K = 30$, mixed-pose calibration beats upright-only in every setting we tested. Conversely, where the calibration data are all upright poses, the ridge regression (\cref{sec:screen}) can hurt performance. 

In \cref{app:glasses}, we provide additional comparative results concerning eyeglasses. With eyeglasses, \modname\ has lower error than SaccadeJS under moderate and steep tilt, but not when upright. In addition, eyeglasses increase the errors for both tools.

\subsection{Benchmarks}\label{sec:benchmarks}

\Cref{tab:benchmarks} summarizes our comparative evaluations of \modname\ against two other lightweight eye-trackers: SaccadeJS and WebEyeTrack. We also compare against UniGaze models, though, as we saw in \cref{sec:calibration}, these are extremely challenging to deploy in a browser (\cref{fig:deployment}) and are thus not really viable options for most scenarios.

\paragraph{Data} 
We use two major benchmarks as test sets: MPIIFaceGaze \citep{zhang2019mpiigaze} and ETH-XGaze \citep{zhang2020ethxgaze}. For both, we limit scoring to people that none of the eye-trackers under consideration here were trained on. 

For MPIIFaceGaze \citep{zhang2019mpiigaze}, this limits testing to participants 13 and 14, because UniGaze trained on p00--p09 and WebEyeTrack trained on p00--p12. For each person, we take 300 images evenly spaced through their recording; the first 100 form a calibration pool and the remaining 200 are test images, scored on the participant's real laptop screen. 

For ETH-XGaze \citep{zhang2020ethxgaze}, we use the 20 labeled people that UniGaze held out for its testing (UniGaze did train on other ETH-XGaze people). ETH-XGaze has no webcam-style screen, so we treat each camera as a webcam at the top edge of a pretend 24-inch screen 60\,cm from the face and score only the frames whose true gaze lands on it. (On MPIIFaceGaze, where we have a real screen, our pretend screen gives errors 3--8\% higher than the real one, with the same ranking.)

\paragraph{Calibration} 
Every eye-tracker gets the same $K$ calibration images per person, evenly spaced through that person's calibration pool, and is scored on the same test images. \modname\ fits its 13-parameter screen model (\cref{sec:screen}) with a generic physical prior, and the residual ridge correction is also active at $K=100$. UniGaze outputs only gaze directions, so it uses \modname's screen calibration. SaccadeJS uses its released ridge calibration, and WebEyeTrack uses MAML plus an affine correction, and we use more adaptation steps than its default.

\begin{table}[tp]
\providecommand{\bestOverall}[1]{{\color{ourpurple}\textbf{#1}}}%
\providecommand{\bestNonUniGaze}[1]{{\color{ourgreen}\textbf{#1}}}%

\ifdefined\XeTeXversion\fontfamily{lmr}\selectfont\renewcommand{\bfdefault}{bx}\fi
\centering\small%
\renewcommand{\arraystretch}{1.13}%
\begin{tabular*}{\linewidth}{@{\extracolsep{\fill}}llrrrrrr@{}}
\toprule
& & & \multirow{2}{*}{BullsEye} & \multirow{2}{*}{SaccadeJS} & \multirow{2}{*}{WebEyeTrack} & \multicolumn{2}{c}{UniGaze} \\
\cmidrule(lr){7-8}
Test & $K$ & $n$ &  &  &  & B16 & H14 \\
\midrule
MPII p13--14 & 0 & 400 & 3.63 & -- & -- & \bestOverall{2.60} & 2.66 \\
 & 5 & 400 & \bestNonUniGaze{2.84} & 6.27 & 3.83 & 1.48 & \bestOverall{1.35} \\
 & 9 & 400 & \bestNonUniGaze{2.77} & 4.26 & 3.19 & 1.36 & \bestOverall{1.24} \\
 & 15 & 400 & \bestNonUniGaze{2.75} & 3.31 & 3.52 & 1.45 & \bestOverall{1.15} \\
 & 100 & 400 & \bestNonUniGaze{2.16} & 2.39 & 3.13 & 1.33 & \bestOverall{1.02} \\
\midrule
ETH-XGaze & 0 & 16{,}721 & 9.11 & -- & -- & 5.54 & \bestOverall{5.17} \\
 & 5 & 16{,}721 & \bestNonUniGaze{7.67} & 11.13 & 16.25 & 4.12 & \bestOverall{3.97} \\
 & 9 & 16{,}721 & \bestNonUniGaze{7.56} & 8.75 & 12.43 & 3.96 & \bestOverall{3.80} \\
 & 15 & 16{,}721 & \bestNonUniGaze{7.18} & 7.29 & 11.36 & 3.85 & \bestOverall{3.62} \\
 & 100 & 16{,}721 & \bestNonUniGaze{4.16} & 4.32 & 10.08 & 2.22 & \bestOverall{1.96} \\
\midrule
\multicolumn{3}{@{}l}{\bfseries Average (8 cal.\ rows)} & \bestNonUniGaze{4.64} & 5.97 & 7.97 & 2.47 & \bestOverall{2.27} \\
\bottomrule
\end{tabular*}
\caption{Benchmark results. \bestOverall{Purple}: lowest overall. \bestNonUniGaze{Green}: lowest excluding UniGaze.
\modname\ shows the lowest mean error of all of the three lightweight tools. UniGaze achieves lower mean error but cannot reliably be deployed in-browser (\cref{fig:deployment}). $K$ is the number of calibration examples per person; SaccadeJS and WebEyeTrack require calibration and are shown as ``--'' for $K=0$. $n$ is the number of test examples. For MPIIFaceGaze, we use only a sample of cases from p13--14, since UniGaze trained on p00--p09 and WebEyeTrack on p00--p12. For ETH-XGaze, we report on frames from the 20 people UniGaze held out for testing. \modname\ and SaccadeJS were not trained on either benchmark.}
\label{tab:benchmarks}
\end{table}

\paragraph{Results}
\Cref{tab:benchmarks} summarizes our benchmark evaluations. \modname\ is the best of the lightweight trackers: it beats SaccadeJS and WebEyeTrack for every calibration level in both benchmarks, and its lead is especially large for small $K$. \modname\ does underperform both UniGaze models, but we saw that UniGaze-B16 (86M parameters; 172\,MB) cannot reliably be deployed in-browser (\cref{sec:calibration}), and UniGaze-H14 is substantially larger (632M parameters; 2.4\,GB). These results point to the conclusion that, for in-browser usage, \modname\ is the most reliable and performant choice.

\section{Conclusion}\label{sec:discussion}

We introduced \modname, a lightweight webcam-based eye-tracker that runs in the browser and supports privacy-preserving federated learning. In our benchmark comparisons (\cref{sec:benchmarks}), \modname\ outperforms the leading in-browser eye-trackers (SaccadeJS, WebEyeTrack). It still trails the larger UniGaze models, but these do not reliably run in the browser (\cref{sec:calibration}).

We believe that two related factors contribute to \modname's success. The first is its use of explicit geometry. Whereas end-to-end models like UniGaze seek to handle the entire face-to-gaze mapping with a single neural network, \modname\ uses explicit components to handle the parts of the problem governed by known 3D projective geometry and physical optics, including head pose, virtual-camera eye leveling, ray-screen intersection, and two-mode fixation/saccade kinematics. Explicit components also enable fast, data-efficient calibration (\cref{sec:screen}); we rely on a 13-parameter model with a rich prior reflecting known aspects of how cameras, screens, and people can interact.

The second major factor driving the success of \modname\ is agent-driven exploration. Historically, developing hybrid systems of this sort has been bottlenecked by engineering friction, especially when it comes to integrating explicit components with learned ones. Throughout \modname's development, coding agents systematically worked through a large part of the potential design space, guided by predefined falsification criteria. This allowed us to iterate quickly to a state-of-the-art design. We anticipate that, as agents lower the cost of testing explicit structure, hybrid designs will increasingly become competitive with end-to-end scaling on both accuracy and engineering speed. 

\section*{Limitations}
Several limitations remain. First, it should be kept in mind that all webcam-based eye-trackers are less accurate than dedicated infrared hardware. \modname\ can achieve 2--3\,cm screen-plane accuracy with an upright head and a calibrated laptop, and roughly 4–8\,cm under head motion or extreme poses. This allows for region- and layout-level attention analysis but is unlikely to provide the accuracy required for word- or character-level reading studies. Second, although we presented evidence that \modname\ is quite robust to diverse head poses, diverse screen designs, and variable camera quality, it remains the case that error rates are much lower for upright poses and standard screens and cameras. Third, the pipeline structure of \modname\ is key to its overall success, but it can also be a source of compounding errors. For example, \modname\ depends heavily on MediaPipe facial landmark detection (\cref{sec:mediapipe}), which detects the face in 99.8\% of MPIIFaceGaze frames but can degrade under heavy eyeglass glare, occlusion, or very low light. A more thorough audit of error rates for other stages of the pipeline would therefore be worthwhile.

\section*{Privacy, ethics, and open release}
Webcam eye-tracking raises legitimate privacy concerns because raw face video is sensitive biometric data. \modname\ processes every video frame locally in the user's browser; during federated learning, only weight deltas are transmitted, with server-side payload caps enforcing that zero video or image pixels are ever uploaded. All Prolific participants provided informed consent and were compensated above platform guidelines. All released open weights are trained exclusively on commercially permissive first-party data and federated data from consenting participants. We release \modname's inference pipeline, WebAssembly LoRA trainer, and Wave~6 weights under permissive open-source licenses to enable privacy-preserving gaze research in the browser.

\section*{Acknowledgments}

We thank our Prolific participants for all of their contributions to this work, and a special thanks to the people who donated data to us for the stress tests.

\bibliography{colm2026conference,eyetracking}
\bibliographystyle{colm2026conference}

\newpage
\appendix

\crefalias{section}{appendix}

\section*{Supplementary materials}

\section{Hierarchical Bayesian calibration and uncertainty}\label{app:calibration}

This appendix gives the details of the calibration model in \cref{sec:screen}.

\paragraph{Prior.}
Let $\mathbf p_0$ be a physical reference configuration: the screen lies in the camera's plane, facing the user, with its top edge centered 10\,mm below the camera; there is no angular offset ($\mathbf b=\mathbf 0$), no depth correction ($\lambda=0$), unit gain ($\mathbf a=\mathbf 1$), and no cubic term ($\mathbf k=\mathbf 0$). We write a user's parameters as $\mathbf p=\mathbf p_0+\boldsymbol\delta$ and whiten the deviation as $\mathbf u=L(\boldsymbol\delta-\boldsymbol\mu)$, where $\boldsymbol\mu$ is the prior mean and $L^\top L=\Sigma^{-1}$ is the prior precision. Because $\Sigma$ is block-diagonal, the first six coordinates of $\mathbf u$ depend only on the camera--screen parameters ($\boldsymbol\omega_s,\mathbf t_s$), and the last seven only on the person parameters ($\mathbf b,\lambda,\mathbf a,\mathbf k$). The prior is
\begin{equation}
  -\log\pi(\mathbf p)=\sum_{k=1}^{6}\frac{\nu+1}{2}\log\!\left(1+\frac{u_k^2}{\nu}\right)+\frac{1}{2}\sum_{k=7}^{13}u_k^2+\text{const.},\qquad \nu=2.
\end{equation}
That is, each decorrelated camera--screen coordinate gets an independent Student-$t$ prior, and the person block gets a Gaussian. $\boldsymbol\mu$ and $\Sigma$ either encode physical defaults ($\boldsymbol\mu=\mathbf 0$ with a diagonal $\Sigma$, as in the benchmarks of \cref{sec:benchmarks}) or are estimated from earlier users' calibrations~(\cref{sec:screen}).

\paragraph{Fitting.}
Each calibration frame $t$ was recorded while the user looked at target $\mathbf s_{k(t)}$. We minimize
\begin{equation}
  \mathcal L(\mathbf p)=\frac{1}{2\sigma_d^2}\sum_t w_t\,\big\|\hat{\mathbf s}_t(\mathbf p)-\mathbf s_{k(t)}\big\|^2-\log\pi(\mathbf p),\qquad \sigma_d=20\,\text{mm}.
\end{equation}
The weight $w_t$ has two factors. The first gives every target the same total weight, however many frames it has. The second, $(1+e_t^2/c^2)^{-1/2}$, down-weights outlier frames, where $e_t$ is the frame's current error and $c=\max(30\,\text{mm},\ 2\operatorname{median}_t e_t)$. We minimize $\mathcal L$ with Levenberg--Marquardt, using finite-difference Jacobians, inside five outer rounds. After each round, we recompute the outlier weights and replace each Student-$t$ term with the weighted quadratic $\frac{1}{2}v_k u_k^2$, where $v_k=(\nu+1)/(\nu+u_k^2)$. These weights make the camera--screen prior redescending: the further the data pull a coordinate from $\boldsymbol\mu$, the weaker the prior's pull back, so an unusual setup (e.g., an external webcam mounted at an angle) is not dragged toward a typical one. Parameters that the targets barely constrain stay near $\boldsymbol\mu$, and with no targets the estimate is simply $\mathbf p_0+\boldsymbol\mu$.

\paragraph{Uncertainty.}
A Laplace approximation at the estimate $\hat{\mathbf p}$ gives the posterior covariance $\Sigma_{\mathbf p}=\big(\sigma_d^{-2}J^\top WJ+L^\top VL\big)^{-1}$, where $J$ is the Jacobian of the calibration predictions, $W$ holds the weights $w_t$, and $V=\operatorname{diag}(v_1,\dots,v_6,1,\dots,1)$. For a new frame $t$, with central-difference Jacobian $G_t=\partial\hat{\mathbf s}_t/\partial\mathbf p$, the predictive covariance is
\begin{equation}
  \Sigma_{s,t}=G_t\Sigma_{\mathbf p}G_t^\top+\hat\sigma_{\text{obs}}^2\,(z_t/z_{\text{cal}})^2\,I_2,
\end{equation}
where $z_t$ is the face's depth, $z_{\text{cal}}$ is its median depth during calibration, and $\hat\sigma_{\text{obs}}$ is the calibration residual scale, shrunk toward a default of 22\,mm when there are few targets. The 90\% credible radius is $r_{90,t}=\sqrt{\chi^2_{2,0.90}\cdot\frac{1}{2}\operatorname{tr}\Sigma_{s,t}}$, the radius for an isotropic Gaussian with the same average variance. The benchmark package reports $r_{90,t}$; the live eye-tracker does not yet use it.

\paragraph{Residual ridge (evaluation only).}
With at least 30 distinct targets, we can also fit a ridge regression from the features listed in \cref{sec:screen} to the residuals $\mathbf s_{k(t)}-\hat{\mathbf s}_t(\hat{\mathbf p})$, leaving out frames whose residual exceeds $\max(60\,\text{mm},\ 3\times\text{the median})$. The ridge strength is chosen by 5-fold cross-validation with folds split by target, and the correction is kept only if it lowers the cross-validated error by at least 5\%. Only the benchmark package uses it; live eye-tracking does not.

\section{Calibration experiments}\label{app:calibration-exp}

\begin{figure}[t]
\centering
\includegraphics[width=0.8\textwidth]{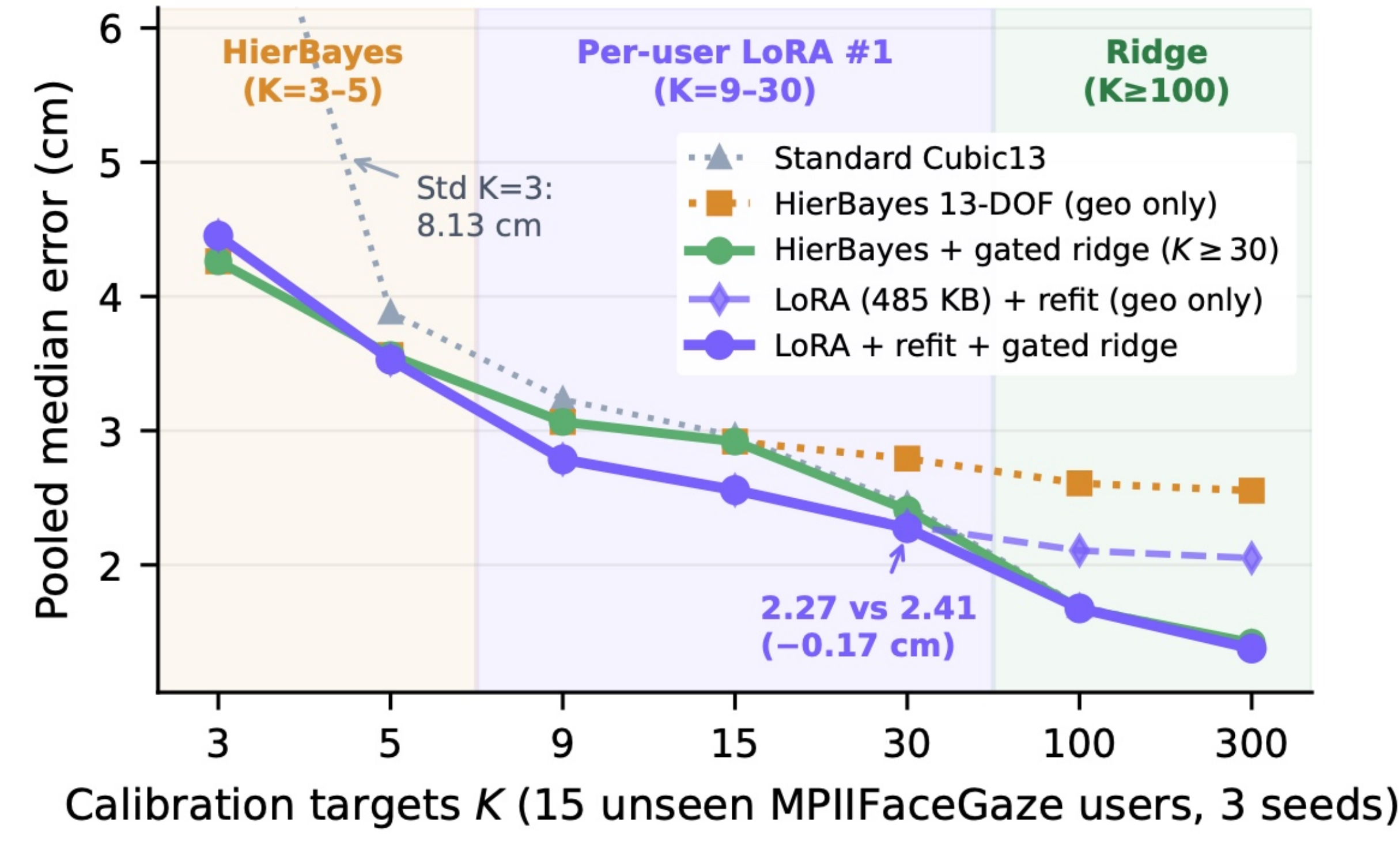}
\caption{Calibration error as the number of calibration targets $K$ grows, for five versions of \modname's calibration, on the 15 MPIIFaceGaze participants (pooled median error over three seeds; Wave~6 network; physical-default prior). See \cref{app:calibration-exp} for what each curve adds.}
\label{fig:calibration}
\end{figure}

\Cref{fig:calibration} shows how much each piece of \modname's calibration (\cref{sec:screen,app:calibration}) contributes. Every curve uses the same Wave~6 network and the same physical-default prior, and is scored on the 15 participants of MPIIFaceGaze \citep{zhang2019mpiigaze}, none of whom the network was trained on. For each participant, we choose $K$ calibration targets spread across the screen (farthest-point sampling), calibrate on the frames for those targets, and score the participant's remaining frames. We repeat this with three seeds and report the median error over all participants and seeds. The five curves are:
\begin{itemize}
  \item \textbf{Standard Cubic13}: the 13-parameter model of \cref{sec:screen}, fitted with only weak regularization in place of the prior.
  \item \textbf{HierBayes (geo only)}: the same model with the prior of \cref{app:calibration}. This is \modname's default calibration.
  \item \textbf{HierBayes + gated ridge}: adds the residual ridge correction, which can switch on once $K \geq 30$.
  \item \textbf{LoRA + refit (geo only)}: per-user adaptation. The participant's calibration frames are also used to fine-tune a rank-8 LoRA and the full ray head (485\,KB; \cref{sec:fl}), after which the 13-parameter model is fitted again.
  \item \textbf{LoRA + refit + gated ridge}: both additions.
\end{itemize}
Three findings stand out:

\paragraph{The prior is what makes calibration with few targets work.} With three targets, the prior roughly halves the error of the standard fit (\stat{8.13 vs.~4.26\,cm}), and it still helps with five. By $K=15$ the two curves meet: once there are enough targets to pin down all 13 parameters, the prior no longer matters.

\paragraph{The 13-parameter model levels off, and the ridge correction keeps improving.} With the prior alone, the error stops improving at about \stat{2.6\,cm} beyond $K=30$. The residual ridge correction keeps improving as targets are added, reaching \stat{1.7\,cm at $K=100$ and 1.4\,cm at $K=300$}, so much of the error that remains at large $K$ is systematic rather than noise.

\paragraph{Per-user LoRA helps only at intermediate budgets.} Fine-tuning the network on the participant's own calibration frames does not help with $K = 3$ or $K=5$, gives the clearest gains between $K=9$ and $K=30$ (e.g., \stat{2.56 vs.\ 2.92\,cm} at $K=15$), and adds almost nothing to the ridge correction at $K \geq 100$.

Together, these results explain the release's choices. The 13-parameter model with the prior delivers most of the achievable accuracy with the 5--15 targets that a typical study can afford, and it needs no weight updates. The ridge correction and per-user LoRA pay off only with longer calibration.

\section{Deployment and calibration experiment}\label{app:deploystudy}

\subsection{Study design}

Participants were recruited through Prolific (US; $N = 66$ enrolled) and took part in a single browser session lasting a median of 17.4 minutes (range 10.7--50.1). The session consisted of (1) consent and webcam permission, (2) a baseline step recording the participant's neutral head position, including the distance between their eyes in the webcam image, (3) a warm-up, (4) the main task, a game called ``Head Pilot Hoops'', and (5) a short questionnaire (seven items on satisfaction, comfort, enjoyment, eyewear, webcam setup, screen size and lighting, plus an optional comment).

Of the 66 enrolled participants, 54 completed the study. The analyzed sample is the 55 participants who completed the game: those 54 plus one who quit during final scoring. Of the other 11, 9 left before completing any hoops (asset-loading failure, camera refusal, face-tracking failure at baseline, discomfort during warm-up, or quitting), and 2 finished play but left during scoring, before their data were saved.

On each trial, a hoop appeared on screen and the participant adopted the instructed head posture. The trial continued only once the software confirmed that the face and both eyes were detected, the head was still, and the posture matched the instruction. Posture was judged by head roll and by the inter-eye distance relative to baseline. A probe was then flashed inside the hoop for about 170\,ms (170--220 ms across participants), and the participant \stat{reacted}. The median response time was 511\,ms (participant medians 358--1,100\,ms). 

The webcam frames immediately before the response were stored as PNG images: two per calibration trial plus one spare, and four per test trial, along with about 50 lead-in frames. If a calibration trial's probe response was not correct, the trial was repeated (median 14 repeats per participant), and only correctly answered trials entered calibration. 

The calibration set comprised 128 hoops: 100 upright, at 100 distinct screen locations, and 28 posed, at a subset of those same locations. The posed hoops were 8 with moderate head roll (achieved median about 19$^{\circ}$), 8 with steep roll (about 31$^{\circ}$), 6 leaning in (inter-eye distance about 1.25$\times$ baseline) and 6 leaning out (about 0.81$\times$). 

The test set comprised 48 hoops in six blocks of eight, each block using the same eight test locations: upright, moderate tilt, steep tilt, lean in, lean out, and moving, in which the head was in motion during the trial. In each tilt block the first four trials were tilted left and the last four right. Block order followed a fixed cycle (upright, moderate tilt, lean in, steep tilt, lean out, moving) with a randomly chosen starting block, which counterbalanced order across participants (5–13 participants per starting block). Play lasted a median of 14.1 minutes (range 8.3–49.1).

The study involved two webcam eye-trackers, \modname\ (Wave 6; \cref{sec:adapt}) and SaccadeJS 1.0, on identical input. The trackers never processed the live video. They ran only on the stored frames, during idle periods and after play, so both saw identical images. Comparisons use only frames for which both trackers produced an estimate, and calibration trials that only one tracker could read were excluded. Each tracker used its own native calibration procedure. Each was refit on nested subsets of the calibration set:
\begin{enumerate}
    \item upright only: $u_k$, $k \in \{1, 3, 5, 9, 13, 15, 20, 30, 50, 100\}$;
    \item mixed upright and posed trials: $m_k, k \in \{5, 9, 13, 15, 20, 30, 50, 100\}$, with posed trials making up 27–44\% of each subset;
    \item upright plus posed trials (30 upright + 12 posed; 100 upright + the 16 tilt trials, the 12 lean trials, or all 28);
    \item no calibration at all, as a baseline.
\end{enumerate}
When fewer than 100 upright trials passed, the largest subsets used all available trials. Every fit was evaluated block by block on the 48 test trials. Error is reported as the median distance between estimated and true gaze position, as a percentage of the screen diagonal. Errors in centimeters assume a 35.56\,cm (14-inch) diagonal for every participant, since physical screen size was not measured.

After play, two further in-browser analyses ran on the same stored frames when the participant's hardware allowed it:

\begin{enumerate}
\item UniGaze-B16 (86M parameters, run on WebGPU) was calibrated on upright subsets ($u_3$ to $u_{100}$) and evaluated on the same test blocks. It completed in 17 of 55 sessions; the rest were skipped for hardware or speed, timed out, or failed.
\item LoRA fine-tuning of \modname\ used the $u_{30}$ frames (about 60) with 32 planned training steps and a cap of about 125\,s, and compared accuracy before and after on the test set. It returned a result in 33 of 55 sessions, of which 14 completed all 32 steps. 
\end{enumerate}

\subsection{Calibration results including UniGaze}\label{app:unigazecal}

\begin{figure}[ht]
    \centering
    \includegraphics[width=0.7\linewidth]{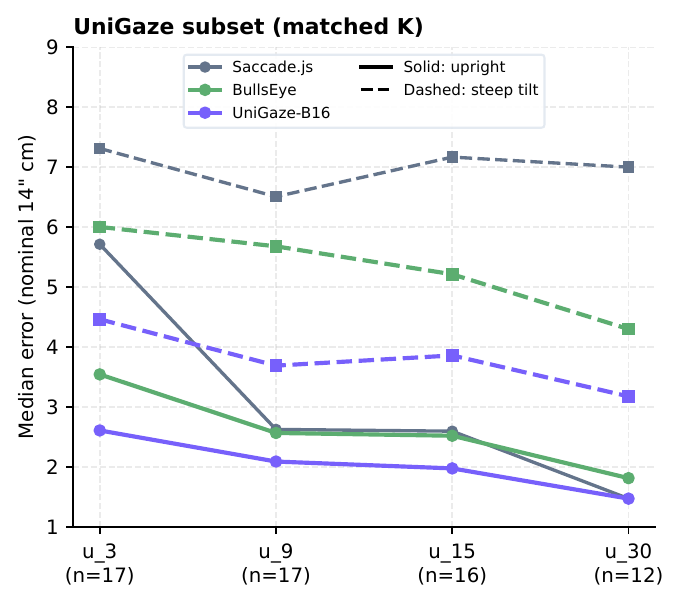}
    \caption{Calibration results for the subset of sessions in the ``Head Pilot Hoops'' study where UniGaze was successfully deployed. The solid lines show error rates for an upright pose, and the dashed lines show error rates for matched samples in which participants were asked to tilt their heads steeply. UniGaze has the lowest overall error rates but is not practical to deploy in-browser. As in \cref{fig:calibration-results}, we see that \modname\ is especially effective compared to SaccadeJS when there is a steep tilt.}
    \label{fig:unigazecal}
\end{figure}

\Cref{fig:unigazecal} reports on calibration results for the subset of sessions in the study where UniGaze was successful (see \cref{fig:deployment}). Both \modname\ and SaccadeJS had 100\% success rates, and their error rates on this subset are included for comparison.

\subsection{Calibration results with and without eyeglasses}\label{app:glasses}

\begin{figure}[ht]
    \centering
    \includegraphics[width=0.7\linewidth]{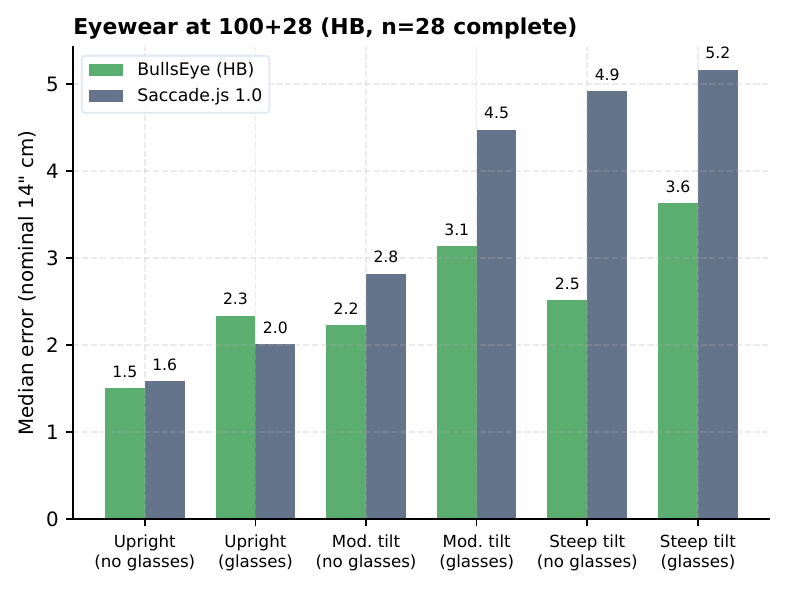}
    \caption{Calibration results from the ``Head Pilot Hoops'' study across a variety of different head positions, with and without eyeglasses.}
    \label{fig:glasses}
\end{figure}

\Cref{fig:glasses} summarizes calibration results across a variety of different head positions, with and without eyeglasses.

\end{document}